\documentclass[conference]{IEEEtran}
\usepackage{times}

\usepackage[numbers]{natbib}
\usepackage{multicol}
\usepackage[bookmarks=true]{hyperref}
\usepackage{amsmath,amssymb}
\usepackage{algorithm}
\usepackage{algpseudocode}
\usepackage{booktabs,graphicx}
\usepackage{graphicx}
\usepackage{capt-of}
\IEEEoverridecommandlockouts
\begin{document}

\title{Code-Guided Policy Learning}

\author{
\authorblockN{
Yaoyutong Shen$^{1}$,
Di Wu$^{3}$,
Dongchen Zheng$^{1,2}$,
Jiahui Chen$^{1,2}$,
Feiran You$^{1}$,
Jiayu Chen$^{1,2}$,
Hongyang Du$^{1,*}$
}
\authorblockA{
$^{1}$The University of Hong Kong
\quad
$^{2}$INFIFORCE
\quad
$^{3}$Tongji University \\
$^{*}$Corresponding author
}
}


%
\IEEEaftertitletext{%
    {\centering
    \includegraphics[width=\textwidth]{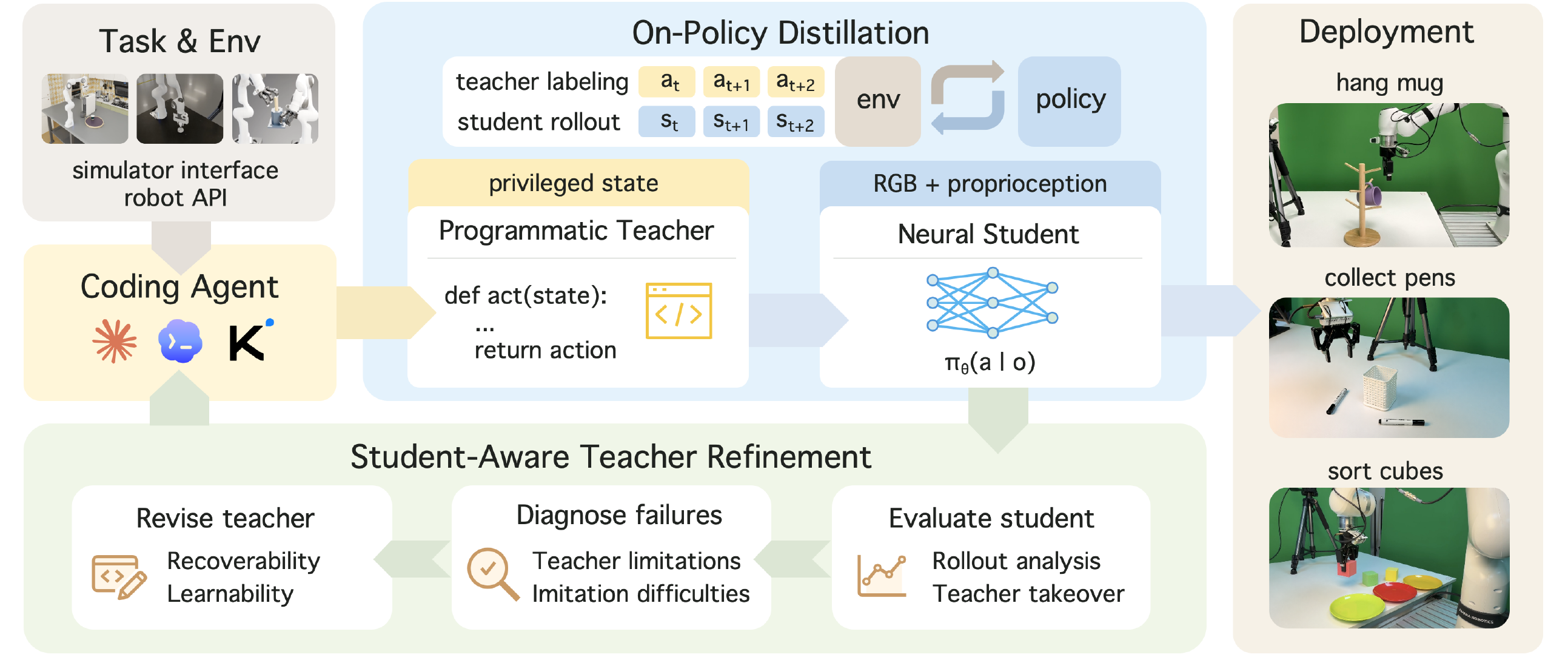}\par}
    \setlength{\abovecaptionskip}{0.5\baselineskip}%
    \captionof{figure}{\textbf{Code-Guided Policy Learning (CGPL) transfers the task-solving capabilities of coding agents into deployable neural policies.} Coding agents construct programmatic teachers using privileged simulator states, which provide action supervision at every state visited by the RGB-based student. This turns code into dense on-policy supervision, and lets the agent improve the student by revising the program itself. CGPL enables robot policy learning without human demonstrations and efficient deployment without privileged information or coding agents at inference time.}
    \label{fig:overview}
}
\maketitle
\begin{abstract}
Recent advances in coding agents have demonstrated remarkable capabilities in solving complex robotic manipulation tasks by generating and iteratively refining executable programs. However, current methods either rely on agents for direct robot control, incurring high latency and inference costs, or deploy executable programs, whose development requires considerable effort to ensure robustness in real-world environments. A promising solution is to distill the task-solving capabilities of coding agents into neural policies, but existing approaches primarily rely on offline demonstration generation, limiting the effectiveness of the capability transfer. In this work, we introduce Code-Guided Policy Learning (CGPL), a general agent-to-policy learning paradigm that leverages executable programs to guide neural policy learning. We instantiate CGPL by enabling coding agents to construct closed-loop programmatic teachers using privileged simulator states, which provide action supervision for RGB-based policies through on-policy distillation. Beyond initial teacher construction, we introduce Student-Aware Teacher Refinement, allowing coding agents to diagnose student failures and iteratively revise teacher programs to improve student learnability. CGPL achieves average success rates of 98.4\% on DexJoCo and 94.4\% on EmbodiedSWE with simple CNN--MLP policies of only 3.1--4.5M parameters, outperforming the strongest learning-based baselines by 23.2 and 28.1 percentage points. We further demonstrate zero-shot sim-to-real transfer across three real-world manipulation tasks, where the learned policies exhibit generalization to object placements, failure recovery, and robustness to external perturbations. Project page: \url{https://yutong021.github.io/CGPL/}
\end{abstract}
\IEEEpeerreviewmaketitle
\section{Introduction}
\label{sec:introduction}
The reasoning and programming capabilities of large language models (LLMs) offer new avenues for robotic task solving. Robot-use agents (RUAs)~\cite{Isola2026RUA} leverage online reasoning to control robots through iterative interactions with the environment, enabling flexible adaptation across diverse tasks~\cite{JustRUA}. Recent evaluations of GPT-6 Astra demonstrate that this approach can outperform robot foundation models on general-purpose manipulation tasks in simulation~\cite{Astranomy}. Another line of work, Code as Policies (CaP), uses LLMs to synthesize robot control programs, allowing efficient robot control without repeated LLM inference~\cite{CaP,RAX}.

Despite these advances, practical deployment of both approaches on real-world robots remains challenging. RUAs rely on continuous LLM inference during execution, incurring substantial costs and latency that limit their suitability for time-sensitive robot control~\cite{Astranomy,FastRUA,Lento}. For CaP, developing control programs that are robust to variations in real-world conditions can require considerable effort in program refinement, physical experimentation, and validation. Instead of relying on LLMs or their generated programs for direct robot control, an alternative is to exploit their task-solving capabilities for policy learning. This motivates our central research question: how can we effectively distill the task-solving capabilities of coding agents into deployable neural policies?

Recent approaches have explored using coding agents to generate demonstrations for downstream policy learning~\cite{GenSim,EmbodiedSWE}. Although these methods can produce diverse and successful trajectories, the resulting supervision remains limited to the states covered by the collected demonstrations. Consequently, learned policies may struggle to recover from deviations encountered during execution due to distribution shift~\cite{DAgger}. 

On-policy distillation via DAgger~\cite{DAgger} can mitigate this limitation but requires access to an expert capable of providing action supervision at states visited by the learner. The programming capabilities of coding agents offer an opportunity to construct such experts as executable programs that can be queried throughout training without repeated LLM inference. Moreover, since these experts are represented as editable programs, feedback from policy learning can in turn inform their refinement by coding agents.

We draw inspiration from Guided Policy Search (GPS)~\cite{GPS}, which leverages trajectory optimization to guide policy learning. A key idea underlying GPS is to alternate between trajectory optimization and policy learning, allowing the optimized trajectories and the learned policy to adapt to each other~\cite{GPS2}. Building upon these principles, we introduce \textbf{Code-Guided Policy Learning (CGPL)}, a general agent-to-policy learning paradigm that enables coding agents to guide neural policy learning through executable programs as intermediate representations of their task-solving capabilities.

In our instantiation of CGPL, we distinguish between programs as task solutions and programs as task solvers. While existing CaP approaches~\cite{CaP,RAX} primarily generate programs as solutions for direct robot control, we construct closed-loop programmatic teachers as queryable task solvers. Each teacher has a policy-aligned interface that maps the current privileged state to a low-level action, analogous to how a neural policy maps observations to actions. Furthermore, an effective task solver is not necessarily a good teacher. By incorporating student feedback into program refinement, we extend the objective of program synthesis beyond task success to student learnability, which reflects how much of the teacher's task performance can be retained by the student after distillation. The resulting RGB-based policies require neither privileged information nor coding agents at inference time and can be deployed directly on real robots via zero-shot sim-to-real transfer.

Our main contributions are summarized as follows:
\begin{itemize}
    \item We introduce \textbf{Code-Guided Policy
    Learning (CGPL)}, a general agent-to-policy learning paradigm
    that enables coding agents to guide neural policy
    learning through executable programs as intermediate
    representations of their task-solving capabilities.

    \item We instantiate CGPL through \textbf{closed-loop programmatic teachers} with policy-aligned interfaces, enabling on-policy distillation into RGB-based policies without human demonstrations. We further introduce \textbf{Student-Aware Teacher Refinement} to improve teacher recoverability and student learnability through student feedback.

    \item We demonstrate that CGPL enables simple CNN--MLP policies with only 3.1--4.5M parameters to solve dexterous and long-horizon manipulation tasks, achieving average success rates of 98.4\% on DexJoCo and 94.4\% on EmbodiedSWE. We further validate CGPL through sim-to-real transfer on three real-world tasks, where policies trained through on-policy distillation exhibit robustness and failure recovery capabilities.
\end{itemize}

\section{Related Work}

\textbf{Programmatic Robot Control.} The CaP paradigm~\cite{CaP} leverages language models to generate executable programs that serve as robot policies. These programs can generate 3D value maps~\cite{VoxPoser} or specify geometric constraints~\cite{ReKep} for motion planning. Executable programs have also been incorporated into RUAs to handle multi-step motions and feedback control, reducing the need for repeated model inference~\cite{PyRUA-Lean,OpenRUA}. Recent work employs coding agents to iteratively refine robot programs based on feedback from environmental interactions~\cite{RAX,PyRUA-Dex,CaP-X}. Further efforts explore how coding agents can accumulate and reuse experience across tasks~\cite{ASPIRE,ACE-CaP-0}. However, programmatic policies can be sensitive to perception errors and struggle with contact-rich tasks~\cite{CaP,PyRUA-Dex}. Direct deployment becomes particularly challenging when programs rely on privileged states that are difficult to estimate on real robots. In simulation, however, privileged states are readily available, allowing these programs to serve as teachers for policy learning. CGPL exploits this opportunity to distill their task-solving capabilities into neural policies that operate without privileged information at deployment.

\textbf{Agents for Robot Policy Learning.} Prior work leverages language models to automate task generation and policy learning in simulation~\cite{GenSim,RoboGen}, design reward functions for reinforcement learning~\cite{Eureka}, or synthesize demonstrations for offline imitation learning~\cite{ScalingUp,EmbodiedSWE}. However, offline demonstrations provide supervision only at states covered by the collected trajectories, leaving learned policies vulnerable to distribution shift during execution~\cite{DAgger}. To mitigate this issue, concurrent work explores generating recovery demonstrations through programmatically induced perturbations~\cite{CodeAsDAgger} and collecting corrective trajectories through agentic interventions~\cite{CoEvoDAgger}. In CGPL, agent-generated programs directly serve as closed-loop teachers for on-policy distillation. Their policy-aligned interfaces allow us to query the teacher at every control step, providing dense supervision.

\textbf{Teacher--Student Policy Learning.} Our method builds on Guided Policy Search~\cite{GPS,GPS2}, interactive imitation learning~\cite{DAgger}, and privileged teacher supervision~\cite{LBC,DextrAHRGB}. These approaches share the goal of transferring task-solving capabilities from teachers to student policies. Recent work further explores on-policy distillation from embodied foundation models~\cite{TILDE}. However, a highly capable teacher does not necessarily yield a high-performing student. To narrow this gap, prior work adapts teachers to student limitations~\cite{A2D,SITT} or guides human teachers based on learner weaknesses~\cite{CLASP}. Concurrent work employs coding agents to refine demonstration generation and training procedures based on student failures~\cite{ADC} or to improve teacher interventions by accumulating recovery skills~\cite{CoEvoDAgger}. In CGPL, coding agents autonomously diagnose student failures and revise the teacher's decision logic to improve both teacher recoverability and student learnability.

\begin{algorithm}[b]
\caption{Code-Guided Policy Learning (CGPL)}
\label{alg:cgpl}
\begin{algorithmic}[1]
\Require Task $\tau$, environment $\mathcal{E}$, coding agent $\mathcal{A}$, maximum refinement rounds $K$
\State $T_0 \gets \Call{ConstructTeacher}{\mathcal{A}, \tau, \mathcal{E}}$
\For{$k = 0, \ldots, K$}
    \State $\pi_k \gets \Call{Distill}{T_k, \mathcal{E}}$
    \State $r_k \gets \Call{Validate}{\pi_k, \mathcal{E}}$
    \If{$k = K$ or $r_k = 1$}
        \State \textbf{break}
    \EndIf
    \State $R_k \gets \Call{Evaluate}{T_k, \pi_k, \mathcal{E}}$
    \State $f_k \gets \Call{Diagnose}{\mathcal{A}, T_k, R_k}$
    \State $T_{k+1} \gets \Call{Refine}{\mathcal{A}, T_k, f_k}$
\EndFor
\State \Return $\pi_{\arg\max_k r_k}$
\end{algorithmic}
\end{algorithm}

\section{Method}

\subsection{Code-Guided Policy Learning}

Given a task specification $\tau$ and a simulation environment $\mathcal{E}$, our goal is to transfer the task-solving capabilities of a coding agent $\mathcal{A}$ into a neural policy $\pi_\theta$ that can independently perform the task without access to the coding agent or privileged simulator states at inference time.

CGPL uses executable programs as intermediate representations to facilitate this transfer. The coding agent constructs a programmatic teacher $T$ that provides action supervision for policy learning. In turn, the behavior of the learned policy reveals limitations of the teacher that may remain undetected when evaluating the teacher in isolation. This feedback enables the coding agent to refine the teacher with the objective of improving the resulting student's task performance.

As illustrated in Fig.~\ref{fig:overview}, we instantiate CGPL through three components: (1) programmatic teacher construction, (2) on-policy distillation, and (3) student-aware teacher refinement. Algorithm~\ref{alg:cgpl} summarizes the overall learning procedure. Starting from an initial teacher $T_0$, we distill each teacher $T_k$ into a newly initialized student $\pi_k$ and evaluate its validation success rate $r_k$. The coding agent analyzes a diagnostic report $R_k$ to identify failure modes $f_k$ and revises $T_k$ accordingly. This process continues until the student achieves 100\% validation success or the refinement budget $K$ is exhausted. We select the student with the highest validation success rate for deployment.
\begin{algorithm}[t]
\caption{On-Policy Distillation}
\label{alg:opd}
\begin{algorithmic}[1]
\Require Teacher $T$, environment $\mathcal E$, distillation rounds $J$
\State Initialize student $\pi_\theta$, auxiliary head $g_\phi$, FIFO buffer $\mathcal D$
\For{$j=0,\ldots,J-1$}
    \State Update mixing coefficient $\beta_j$
    \For{each collection step $t$}
        \State Obtain $s_t,o_t,z_t$
        \State $a_t^T \gets T(s_t)$
        \State $y_t \gets \textsc{Encode}(p_t,a_t^T)$
        \State $a_t^S \gets \textsc{Decode}(p_t,\pi_\theta(o_t))$
        \State Execute $a_t^T$ with probability $\beta_j$, else $a_t^S$
        \State Append $(o_t,y_t,z_t)$ to $\mathcal D$
    \EndFor
    \State Optimize $\theta,\phi$ on $\mathcal D$ using $\mathcal L$
\EndFor
\State \Return $\pi_\theta$
\end{algorithmic}
\end{algorithm}
\subsection{Programmatic Teacher Construction}

A program that successfully executes a task may rely on an internal execution history, such as a sequence of previously completed subtasks. During on-policy distillation, however, the student determines the states encountered during its rollouts. The teacher must therefore be able to provide action supervision even when the preceding actions were taken by the student.

To provide action supervision at student-visited states, we use a coding agent to construct a closed-loop programmatic teacher $T$ with a policy-aligned interface. Specifically, we formulate the teacher as a Markov policy that maps the current privileged simulator state $s_t$ to a robot action $a_t^T$:
\begin{equation}
    a_t^T = T(s_t).
\end{equation}
The state $s_t$ includes object poses, robot states, and contact information. The teacher infers task progress from the current state, allowing it to be queried independently at each control step without maintaining an internal execution history. Although the teacher and student have access to different observations, both produce a low-level action at each control step.

We provide the coding agent with a task description, robot and simulator interfaces, success criteria, a specification of the student's observations, and tools for program development and evaluation. The agent iteratively develops and evaluates the teacher in simulation, taking into account three objectives: task success, recoverability, and student learnability.

Task success measures the teacher's ability to complete the task when executing its own actions. Recoverability concerns its ability to complete the task from states resulting from imperfect student execution. Before a student is trained, the agent can approximate teacher recoverability by injecting action execution noise to simulate states that the student may encounter during policy rollout. To promote student learnability, the agent is also encouraged to consider whether the information underlying the teacher's decisions can be inferred from the student's observations. These initial design considerations are subsequently informed by feedback from student rollouts.
\subsection{On-Policy Distillation}

We distill the programmatic teacher into an RGB-based policy $\pi_\theta$ with observations $o_t=(I_t,p_t)$, where $I_t$ and $p_t$ denote RGB images and robot proprioception, respectively. To obtain student action labels $y_t$, \textsc{Encode} converts the teacher's absolute pose targets into relative position and rotation commands with respect to the current robot pose, retains absolute joint targets, and normalizes the resulting action vector. Conversely, \textsc{Decode} denormalizes student predictions and converts relative pose commands back into absolute pose targets using the current robot pose for execution.

To mitigate distribution shift, we implement On-Policy Distillation using online DAgger~\cite{DAgger}, as summarized in Algorithm~\ref{alg:opd}. At each control step, the teacher provides an action label for the current state, regardless of which policy controls the robot. The teacher action is executed with probability $\beta_j$, and the student action otherwise. Across distillation rounds $j$, the mixing coefficient $\beta_j$ decreases linearly from 1 to a prescribed minimum, allowing early rollouts to reach later task phases under teacher guidance while gradually exposing the student to its own state distribution. Collected samples are stored in a fixed-capacity FIFO buffer $\mathcal D$ to train the student after data collection in each round.

\noindent\textbf{Privileged Auxiliary Supervision.} While the teacher directly accesses object states, the student must infer task-relevant spatial information from its observations. To facilitate spatial representation learning, we introduce an auxiliary head $g_\phi$ that predicts privileged object states $z_t$ from the student's shared features $f_\theta(o_t)$. The training objective combines the behavioral cloning (BC) loss and the auxiliary loss:
\begin{align}
    \mathcal L &= \mathcal L_{\rm BC}+\lambda\mathcal L_{\rm aux},\\
    \mathcal L_{\rm BC} &= \mathbb E_{\mathcal D}[\mathrm{MSE}(\pi_\theta(o_t),y_t)],\\
    \mathcal L_{\rm aux} &= \mathbb E_{\mathcal D}[\ell_{\rm Huber}(g_\phi(f_\theta(o_t)),z_t)],
\end{align}
where $z_t$ includes object poses and object positions relative to robot control frames, both normalized, and $\lambda$ weights the auxiliary loss. The auxiliary head is used only during training, and the deployed policy requires no privileged information.

\begin{table*}[!t]
\centering
\caption{\textbf{Success rates (\%, mean $\pm$ std) on DexJoCo under the rand-obj setting.} The best and second-best results are bolded and underlined respectively.}
\label{tab:dexjoco_baselines}

\newcommand{\sr}[2]{\ensuremath{#1{\scriptstyle\,\pm\,#2}}}
\newcommand{\best}[2]{\sr{\mathbf{#1}}{#2}}
\newcommand{\second}[2]{\sr{\underline{#1}}{#2}}

\setlength{\tabcolsep}{4pt}
\begin{tabular*}{\textwidth}{@{\extracolsep{\fill}}lcccccccc@{}}
\toprule
& \multicolumn{5}{c}{\textbf{Human Demos}}
& \textbf{CaP}
& \textbf{Agent Demos}
& \textbf{Ours} \\
\cmidrule(lr){2-6}
\cmidrule(lr){7-7}
\cmidrule(lr){8-8}
\cmidrule(lr){9-9}
\textbf{Task}
& \textbf{DP-T}
& \textbf{DP-C}
& \textbf{ACT}
& $\boldsymbol{\pi_{0.5}}$
& \textbf{GR00T}
& \textbf{PyRUA-Dex}
& \textbf{ADC}
& \textbf{CGPL} \\
\midrule
\multicolumn{9}{l}{\textit{Single-arm}} \\

Hammer Nail
& \sr{81.3}{3.1} & \sr{58.7}{4.2}
& \sr{50.0}{7.2} & \sr{84.7}{5.0}
& \sr{67.3}{4.2} & \second{98.0}{3.5}
& \sr{53.3}{1.2} & \best{100.0}{0.0} \\

Click Mouse
& \sr{62.0}{2.0} & \sr{74.0}{5.3}
& \sr{61.3}{3.1} & \sr{64.7}{8.1}
& \sr{85.3}{3.1} & \second{98.7}{2.3}
& \sr{98.0}{0.0} & \best{100.0}{0.0} \\

Pick Bucket
& \sr{83.3}{3.1} & \sr{70.0}{2.0}
& \sr{64.0}{4.0} & \sr{84.0}{7.2}
& \sr{72.0}{6.0} & \best{99.3}{1.2}
& \second{98.7}{2.3} & \sr{97.3}{2.3} \\

Pinch Tongs
& \sr{22.7}{5.8} & \sr{57.3}{6.4}
& \sr{31.3}{3.1} & \sr{24.0}{6.9}
& \sr{12.7}{2.3} & \best{100.0}{0.0}
& \second{98.7}{1.2} & \sr{95.3}{1.2} \\

Fold Glasses
& \sr{53.3}{3.1} & \sr{54.0}{15.9}
& \sr{47.3}{11.0} & \sr{72.0}{3.5}
& \sr{27.3}{2.3} & \second{88.0}{10.6}
& \sr{30.7}{9.5} & \best{98.0}{2.0} \\

Water Plant
& \sr{84.0}{3.5} & \sr{63.3}{3.1}
& \sr{47.3}{4.6} & \sr{88.7}{3.1}
& \sr{72.7}{1.2} & \sr{92.0}{2.0}
& \best{100.0}{0.0} & \second{99.3}{1.2} \\

\midrule
\multicolumn{9}{l}{\textit{Bimanual}} \\

Unlock iPad
& \sr{8.0}{2.0} & \second{52.0}{2.0}
& \sr{9.3}{3.1} & \sr{36.0}{14.4}
& \sr{12.7}{11.0} & \best{100.0}{0.0}
& \sr{44.0}{8.7} & \best{100.0}{0.0} \\

Hanoi
& \sr{24.7}{4.6} & \sr{12.7}{3.1}
& \sr{6.0}{2.0} & \sr{23.3}{7.0}
& \sr{0.7}{1.2} & \second{99.3}{1.2}
& \best{100.0}{0.0} & \sr{98.0}{2.0} \\

Assembly
& \sr{4.7}{3.1} & \sr{3.3}{1.2}
& \sr{0.0}{0.0} & \sr{2.7}{2.3}
& \sr{0.7}{1.2} & \second{34.0}{2.0}
& \sr{10.7}{5.8} & \best{94.0}{2.0} \\

Microwave
& \sr{73.3}{11.6} & \sr{54.0}{12.5}
& \sr{66.0}{2.0} & \sr{60.0}{5.3}
& \sr{50.7}{4.6} & \second{97.3}{2.3}
& \best{100.0}{0.0} & \best{100.0}{0.0} \\

Photograph
& \sr{56.7}{4.6} & \sr{24.0}{8.7}
& \sr{7.3}{1.2} & \sr{54.7}{8.1}
& \sr{40.7}{7.0} & \sr{66.7}{4.2}
& \second{93.3}{2.3} & \best{100.0}{0.0} \\

\midrule
\textbf{Average}
& \sr{50.4}{1.4} & \sr{47.6}{2.0}
& \sr{35.5}{2.0} & \sr{54.1}{1.8}
& \sr{40.2}{0.3} & $\underline{88.5}$
& \sr{75.2}{0.1} & \best{98.4}{0.5} \\
\bottomrule
\end{tabular*}

\vspace{2pt}
\begin{minipage}{\textwidth}
\end{minipage}
\end{table*}

\begin{table}[!b]
\centering
\caption{\textbf{EmbodiedSWE success rates (\%).} EmbodiedSWE-Gen results are obtained by fine-tuning SmolVLA on 400 generated demonstrations per task. CGPL uses on-policy teacher labels.}
\label{tab:embodiedswe_completed}

\begin{tabular*}{\columnwidth}{@{}l@{\extracolsep{\fill}}cc@{}}
\toprule
Task & EmbodiedSWE-Gen & CGPL \\

\midrule
Coffee                & 34.0 & \textbf{99.3} \\
PC GPU                           & 81.0 & \textbf{100.0} \\
Clear Organic Objects& 50.0 & \textbf{92.0} \\
Pen Holder           & 59.0 & \textbf{95.3} \\
Tool Packing                     & \textbf{94.0} & 71.3 \\
Bulb                             & 75.0 & \textbf{98.7} \\
Nut Thread                       & 62.0 & \textbf{100.0} \\
Slice                 & 75.0 & \textbf{98.7} \\
\midrule

Average & 66.3 & \textbf{94.4} \\
\bottomrule
\end{tabular*}
\end{table}
\subsection{Student-Aware Teacher Refinement}

A successful task solver is not necessarily an effective teacher. During on-policy distillation, a teacher may fail to provide effective corrective actions when the student deviates from the teacher's nominal trajectories. Even when the teacher succeeds, its actions may be difficult for the student to imitate. We therefore refine the teacher program based on student feedback, with the objective of maximizing the student's task success after distillation. Each refinement round consists of three steps.

\noindent\textbf{Evaluate.} We automatically generate a diagnostic report comparing teacher and student rollouts. An agent-written function maps simulator states to task phases, allowing us to identify where failures occur and how long each policy spends in each phase. The report also includes BC training losses to assess how well the student fits teacher labels on the training data, and phase-wise imitation errors to measure action discrepancies between the teacher and student. To assess teacher recoverability, we replay failed student episodes and let the teacher take over at a predefined step for the remainder of each episode. We define takeover success rate (SR) as the fraction of these episodes successfully completed by the teacher.

\noindent\textbf{Diagnose.} Low takeover SR suggests limited teacher recoverability, while high BC losses or large imitation errors may indicate poor learnability because the teacher relies on information that the student cannot infer from its observations or is overly sensitive to small state changes. For example, a teacher may prescribe substantially different actions for states that are nearly indistinguishable from the student's observations. When the student spends substantially longer than the teacher in a particular phase despite small imitation errors, minor action discrepancies may have accumulated and hindered task progress. Guided by these signals, the coding agent inspects failed trajectories and teacher code, and conducts targeted experiments to identify which aspects of the teacher's decision logic hinder recovery or imitation.

\noindent\textbf{Refine.} To improve recoverability, the coding agent can introduce corrective behaviors for states reached after student errors. To improve learnability, it can base teacher decisions on cues available to the student, smooth action transitions, or encode task progress in the student's proprioceptive observations. For example, the teacher can adopt distinct hand postures during grasping and carrying, allowing the student to distinguish these phases from its finger joint angles, a strategy reminiscent of cognitive offloading~\cite{cognitive}. Within each refinement round, the agent can evaluate successive revisions through teacher success and takeover SR without retraining the student. The effect of these revisions on student learnability is then evaluated by distilling the refined teacher into a new student trained from scratch.
\section{Experiments}

\noindent\textbf{Research questions.} We design our experiments to answer four research questions:
(1) Can CGPL effectively distill the task-solving capabilities of coding agents into RGB-based neural policies? (Sec.~\ref{sec:exp_distillation})
(2) How do on-policy distillation and privileged auxiliary supervision contribute to policy learning? (Sec.~\ref{sec:exp_ablation})
(3) Can coding agents improve student performance by refining programmatic teachers based on student feedback? (Sec.~\ref{sec:exp_refinement})
(4) Can the learned policies be deployed on real-world robots via zero-shot sim-to-real transfer? (Sec.~\ref{sec:exp_real_world})

\noindent\textbf{Experimental setup.} We evaluate CGPL on 11 dexterous manipulation tasks from DexJoCo~\cite{DexJoCo} under the rand-obj setting and eight long-horizon, fine-grained manipulation tasks from EmbodiedSWE~\cite{EmbodiedSWE}. Unless otherwise specified, we use Codex with GPT-6.1-Sol as the coding agent. The student uses convolutional neural networks (CNNs) to encode RGB images. The resulting features are concatenated with robot proprioception and fed into two multilayer perceptrons (MLPs) for action prediction and auxiliary state prediction, respectively. The deployed policies contain only 3.1--4.5M parameters. In our main experiments, we construct an initial teacher and perform at most one round of student-aware teacher refinement per task. In simulation, we evaluate each student policy across three test seeds, with 50 episodes per seed. Additional implementation details are provided in Appendix~\ref{app:implementation}.
\subsection{Distilling Coding Agents into Neural Policies}
\label{sec:exp_distillation}

\noindent\textbf{Results on DexJoCo.} Table~\ref{tab:dexjoco_baselines} compares CGPL with five policies trained on 100 human demonstrations per task~\cite{DexJoCo} and PyRUA-Dex~\cite{PyRUA-Dex}, a CaP method that executes agent-generated programs. We additionally compare against Agentic Data Curation (ADC)~\cite{ADC}, which employs coding agents to iteratively refine demonstration generation and policy training based on student feedback. We reproduce ADC on DexJoCo, with implementation details provided in Appendix~\ref{app:implementation}. CGPL achieves an average success rate of 98.4\%, outperforming all five policies trained on human demonstrations on every task. CGPL also outperforms ADC and PyRUA-Dex by 23.2 and 9.9 percentage points on average, respectively. The advantage of CGPL is particularly pronounced on Assembly, where sustained contact poses a challenge for programmatic control~\cite{PyRUA-Dex}. CGPL achieves 94.0\% success on this task, compared to 10.7\% for ADC and 34.0\% for PyRUA-Dex.

\noindent\textbf{Results on EmbodiedSWE.} We compare CGPL with EmbodiedSWE-Gen~\cite{EmbodiedSWE}, which expands verified agent-generated solutions into diverse offline demonstration datasets for BC. CGPL independently constructs programmatic teachers and distills them into RGB-based policies through on-policy supervision. As shown in Table~\ref{tab:embodiedswe_completed}, CGPL outperforms EmbodiedSWE-Gen on seven out of eight tasks, with an average success rate of 94.4\% compared to 66.3\%. We further investigate the effect of additional teacher refinement rounds on Tool Packing, the only task where CGPL underperforms EmbodiedSWE-Gen, in Sec.~\ref{sec:exp_refinement}.

\noindent\textbf{Cost and time.} We further evaluate CGPL's efficiency in both teacher development and policy training on DexJoCo. Privileged simulator states simplify teacher construction and refinement by removing the need for task-specific perception logic. As shown in Table~\ref{tab:computational_cost}, CGPL requires an average of 1.43 agent hours per task, compared to 17.36 for PyRUA-Dex and 2.75 for ADC. Using the same coding agent model, CGPL reduces the estimated API cost by 56.3\% compared to ADC, from \$13.74 to \$6.00 per task. Including data collection and retraining after teacher refinement, CGPL requires an average of 3.93 hours of policy training per task, compared to 18.72 hours for ADC. 
\begin{table}[!b]
\centering
\caption{\textbf{Computational cost on DexJoCo.}
All metrics are averaged over 11 tasks.
Training time includes data collection.}
\label{tab:computational_cost}

\begin{tabular*}{\columnwidth}{@{}l@{\extracolsep{\fill}}ccc@{}}
\toprule
Metric & PyRUA-Dex & ADC & CGPL \\
\midrule
Initial development (h) & 13.00 & \textbf{0.67} & 0.97 \\
Refinement (h) & 4.36 & 2.08 & \textbf{0.46} \\
Total agent time (h) & 17.36 & 2.75 & \textbf{1.43} \\
Agent tokens (M) & 336 & 80.6 & \textbf{35.9} \\
API cost (\$) & -- & 13.74 & \textbf{6.00} \\
\midrule
Policy training (h) & -- & 18.72 & \textbf{3.93} \\
\bottomrule
\end{tabular*}
\end{table}

\noindent\textbf{Different coding agent models.} We further evaluate CGPL with Claude Sonnet 5.5 and Qwen4-Max on all 11 DexJoCo tasks using the same agent harness and policy training pipeline. As shown in Table~\ref{tab:agent_models}, CGPL achieves average success rates of 87.6\% and 70.3\% with Claude Sonnet 5.5 and Qwen4-Max, respectively. Both exceed the strongest human-demonstration baseline (54.1\%). Despite differences in average performance, all three models achieve median success rates above 90\%, with performance gaps concentrated in a few challenging tasks. GPT-6.1-Sol achieves the highest success rate while incurring the lowest estimated API cost. Detailed per-task results are provided in Appendix~\ref{app:additional}.

\begin{table}[!t]
\centering
\caption{\textbf{Comparison of coding agent models on DexJoCo.}
All metrics are computed across 11 tasks.}
\label{tab:agent_models}

\setlength{\tabcolsep}{3pt}
\begin{tabular*}{\columnwidth}{@{}l@{\extracolsep{\fill}}cccc@{}}
\toprule
Model
& \shortstack{Mean SR\\(\%) $\uparrow$}
& \shortstack{Median SR\\(\%) $\uparrow$}
& \shortstack{API Cost\\(\$) $\downarrow$}
& \shortstack{Agent Time\\(h) $\downarrow$} \\
\midrule
GPT-6.1-Sol
& \textbf{98.4} & \textbf{99.3}
& \textbf{6.00} & \textbf{1.43} \\
Claude Sonnet 5.5
& 87.6 & 97.3
& 11.93 & 2.76 \\
Qwen4-Max
& 70.3 & 92.7
& 28.91 & 3.27 \\
\bottomrule
\end{tabular*}
\end{table}
\subsection{Ablation of Distillation Components}
\label{sec:exp_ablation}

We investigate the contributions of on-policy distillation (OPD) and privileged auxiliary supervision (Aux) on DexJoCo. We evaluate BC and OPD with and without Aux, using the same programmatic teacher across all four variants for each task. Detailed per-task results are provided in Appendix~\ref{app:additional}.

\begin{figure}[!t]
\centering
\includegraphics[width=\columnwidth]{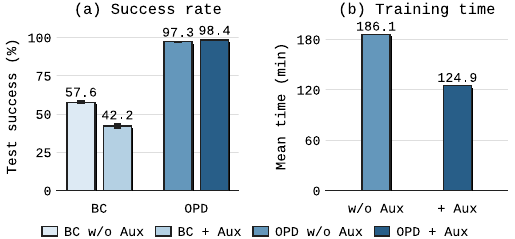}\par

\caption{\textbf{Ablation of distillation components on DexJoCo.}
(a) Final student test success rates for behavioral cloning (BC)
and on-policy distillation (OPD), with and without privileged
auxiliary supervision (Aux).
(b) Average training time per distillation run across all
11 tasks, comparing OPD with and without Aux.
Error bars indicate standard deviations across three test seeds.}
\label{fig:ablation}
\end{figure}

\noindent\textbf{Effect of on-policy supervision.} BC trains exclusively on teacher-generated trajectories, whereas OPD additionally queries the teacher at student-visited states. As shown in Fig.~\ref{fig:ablation}(a), OPD increases the average success rate from 57.6\% to 97.3\% without Aux, and from 42.2\% to 98.4\% with Aux. These results suggest that supervision at student-visited states is crucial for effective policy distillation, both with and without auxiliary supervision.

\noindent\textbf{Effect of auxiliary supervision.} Under OPD, Aux reduces the average training time by 32.9\%, from 186.1 to 124.9 minutes (Fig.~\ref{fig:ablation}(b)), while improving the final success rate from 97.3\% to 98.4\%. This acceleration may stem from auxiliary supervision facilitating the learning of task-relevant spatial representations. Interestingly, adding Aux to BC decreases the average success rate from 57.6\% to 42.2\%. This decline is largely driven by Photograph and Unlock iPad, where success rates drop from 100\% and 98\%, respectively, to 0\%. On both tasks, BC with Aux achieves zero validation success throughout training despite the BC loss decreasing to approximately $10^{-5}$. OPD with Aux achieves 100\% success on both tasks, suggesting that accurately fitting teacher actions on demonstration trajectories alone is insufficient for reliable closed-loop execution.
\begin{figure*}[!t]
\centering
\includegraphics[width=\textwidth]{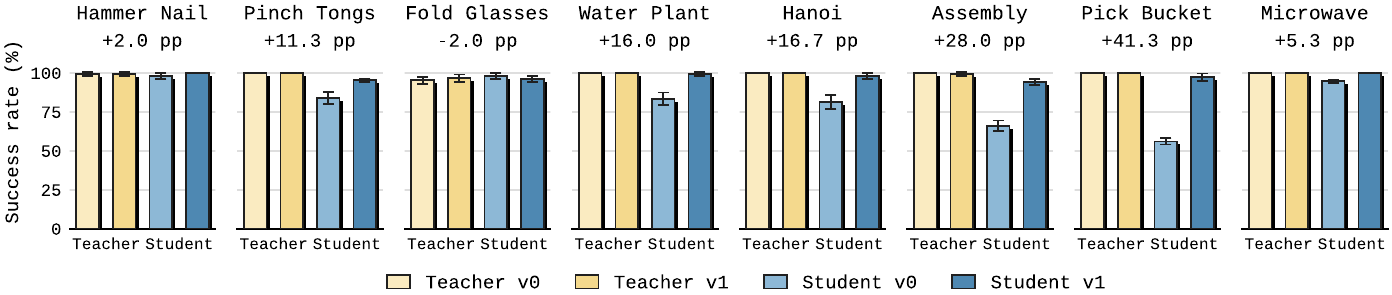}
\caption{\textbf{Student-aware teacher refinement on DexJoCo.}
We report teacher development success and student test success before (v0) and after (v1) one refinement round. Numbers above the bars give the change in student test success in percentage points.}
\label{fig:teacher_refinement}
\end{figure*}
\subsection{Improving Policy Learning through Teacher Refinement}
\label{sec:exp_refinement}

\noindent\textbf{Effect of teacher refinement.}
The initial students achieve 100\% success on three of the 11 DexJoCo tasks. On the remaining eight, the coding agent performs one round of teacher refinement using feedback from student rollouts, and we train a new student from scratch. Student test success improves on seven of these tasks (Fig.~\ref{fig:teacher_refinement}). Across all eight, mean student test success rises from 82.7\% to 97.5\% (+14.8 percentage points), while mean teacher success on the development set remains nearly unchanged (99.3\% vs. 99.4\%). Students improve on all six tasks where teacher success is unchanged. On Assembly, student success increases from 66.0\% to 94.0\% despite a slight decrease in teacher success. Conversely, on Fold Glasses, the only task where teacher success increases, student success drops from 98.0\% to 96.0\%. Based on validation performance, we retain the initial student for this task. These results suggest that teacher success alone is insufficient to assess teaching effectiveness.

\begin{figure*}[!t]
\centering
\includegraphics[width=\textwidth]{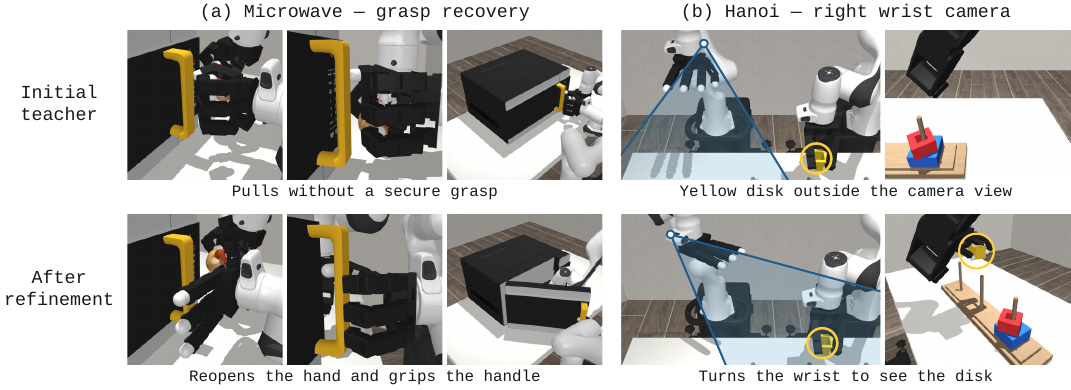}
\caption{\textbf{Grasp recovery and disk visibility on DexJoCo.}
(a) After a missed grasp, the refined teacher reopens its hand and grasps the microwave handle (yellow).
(b) Blue shading marks the right wrist camera's field of view in a plane through the disk center. The rightmost column shows the corresponding camera images.}
\label{fig:refinement_cases}
\end{figure*}

\noindent\textbf{Case studies.}
Fig.~\ref{fig:refinement_cases} illustrates two limitations that the teacher's own success rate fails to capture: poor recoverability and limited student learnability. Both teacher versions solve all 150 development episodes on each task.

On Microwave, the initial teacher continues pulling after a missed grasp because it retries only when the arm nearly stops. To improve recoverability, the coding agent adds a rule to reopen the hand and retry if the fingers curl while the palm is too far from the handle. Evaluated on the same six failed student rollouts with takeover at step~550, the refined teacher recovers four episodes, compared to one for the initial teacher. Student test success rises from 94.7\% to 100\%. 

On Hanoi, the left hand carries the yellow disk outside the right wrist camera's field of view. While the teacher has direct access to the disk's pose, the student must infer it from visual observations. To improve student learnability, the agent reorients the idle right wrist to keep the disk visible to the student during the transfer. With this change and smoother left-hand commands, student test success rises from 81.3\% to 98.0\%.

\begin{figure}[!t]
\centering
\includegraphics[width=\columnwidth]{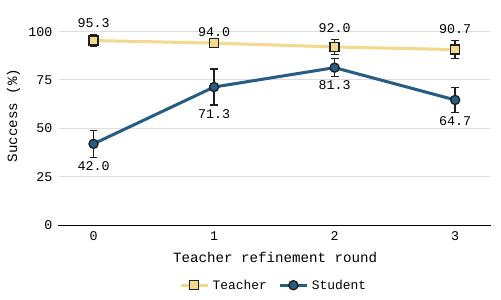}
\caption{\textbf{Success across teacher versions on Tool Packing.}
Round~0 shows the initial teacher and its student. Error bars indicate the standard deviation across three evaluation seeds with 50 episodes each.}
\label{fig:tool_packing_rounds}
\end{figure}

\noindent\textbf{Additional refinement rounds.}
We extend the refinement budget from one to three rounds on Tool Packing, the EmbodiedSWE task with the lowest CGPL success rate. As shown in Fig.~\ref{fig:tool_packing_rounds}, student test success rises from 42.0\% to 71.3\% after one refinement and reaches 81.3\% after two, before declining to 64.7\% after three. Following Algorithm~\ref{alg:cgpl}, we select the student with the highest validation success (80.0\%), which achieves a test success rate of 81.3\%, exceeding the one-round result in Table~\ref{tab:embodiedswe_completed} by 10.0 percentage points.

\subsection{Real-World Deployment}
\label{sec:exp_real_world}

\begin{figure}[!t]
\centering
\includegraphics[width=\columnwidth]{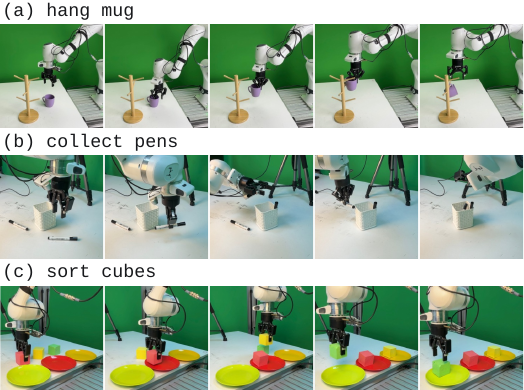}
\caption{\textbf{Zero-shot sim-to-real transfer across three
real-world manipulation tasks.}
Each row shows a successful execution of an RGB-based policy
trained entirely in simulation.
Frames are ordered chronologically from left to right.}
\label{fig:real_world}
\end{figure}

We evaluate zero-shot sim-to-real transfer of RGB-based policies learned through CGPL on three real-world manipulation tasks: Hang Mug, Collect Pens, and Sort Cubes.

\noindent\textbf{Experimental setup.}
We use a Franka Research 3 robot equipped with a Robotiq 2F-85 gripper and two RGB cameras, one fixed and one wrist-mounted. For each task, we construct a corresponding MuJoCo environment using measured object geometries and calibrated camera poses. We apply domain randomization to visual appearance, object configurations, and dynamics during policy training. All policies are trained entirely in simulation and deployed on the real robot without fine-tuning. At deployment, the policies predict relative end-effector pose commands and absolute gripper width targets at 20~Hz. Additional implementation details are provided in Appendix~\ref{app:real_world}.

\noindent\textbf{Zero-shot sim-to-real transfer.}
We conduct 15 real-world trials per task without policy fine-tuning. Fig.~\ref{fig:real_world} illustrates successful executions of all three tasks. In Hang Mug, the robot successfully hangs the mug on the rack in all 15 trials (100\%). In Collect Pens, the robot inserts at least one pen into the holder in 13/15 trials (86.7\%) and both pens in 9/15 trials (60.0\%). In Sort Cubes, the robot correctly places all three cubes onto their corresponding colored plates in 14/15 trials (93.3\%). 

\begin{figure}[!t]
\centering
\includegraphics[width=\columnwidth]{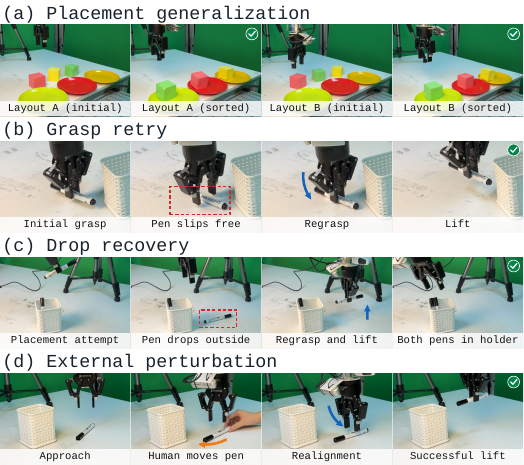}
\caption{\textbf{Generalization, failure recovery, and robustness
to external perturbations.}
(a) The policy sorts cubes under different initial layouts.
(b) The policy retries a failed grasp.
(c) The policy regrasps a dropped pen and completes insertion.
(d) The policy adjusts its motion after a human displaces the pen.
Red dashed boxes indicate failures, while blue and orange arrows
indicate corrective motions and external perturbations, respectively.}
\label{fig:real_world_recovery}
\end{figure}

\noindent\textbf{Generalization to object placements.}
In Collect Pens, we vary the initial positions of both the pens and the pen holder. The policy adjusts its grasping and insertion motions accordingly. In Sort Cubes, we swap the initial positions of the cubes while keeping the plates fixed. As shown in Fig.~\ref{fig:real_world_recovery}(a), the policy correctly sorts the cubes by color across different initial layouts.

\noindent\textbf{Failure recovery and robustness to perturbations.}
In Collect Pens, the learned policy exhibits spontaneous recovery behaviors, including retrying unsuccessful grasps and regrasping pens dropped during transport (Fig.~\ref{fig:real_world_recovery}(b--c)). We further test robustness to external perturbations by manually moving a pen during execution. As shown in Fig.~\ref{fig:real_world_recovery}(d), the policy redirects its motion toward the displaced pen and successfully grasps it. These observations suggest that the recovery behaviors learned through on-policy distillation in simulation can transfer to the real world.
\section{Conclusion}

In this work, we introduced CGPL, a general agent-to-policy learning paradigm that leverages executable programs as intermediate representations of coding agents' task-solving capabilities. Through on-policy distillation, CGPL enables compact RGB-based policies to acquire dexterous and long-horizon manipulation skills without human demonstrations. We further demonstrated zero-shot sim-to-real transfer across three real-world tasks, where the learned policies generalized to different object placements, recovered from failures, and adapted to external perturbations.

Our results suggest that program synthesis for policy learning should optimize not only task success but also the effectiveness of programs as teachers. By incorporating student feedback into program refinement, coding agents can improve student performance even when teacher performance remains unchanged. These findings highlight the potential of coding agents to both construct and adapt supervision for robot policy learning.

More broadly, CGPL offers a perspective on how advances in the reasoning and programming capabilities of coding agents can translate into advances in robot learning. As coding agents become increasingly capable, we envision agent-to-policy learning as a promising avenue for transferring their growing task-solving capabilities into efficient and deployable robot policies.
\clearpage
\bibliographystyle{plainnat}
\bibliography{references}
\clearpage
\appendices
\raggedbottom

\section{Implementation Details}
\label{app:implementation}

\begin{table}[!b]
\centering
\caption{\textbf{Student architecture and training
hyperparameters on DexJoCo.}}
\label{tab:app_settings}

\begin{tabular*}{\columnwidth}
{@{\extracolsep{\fill}}lr@{}}
\toprule
Parameter & Value \\
\midrule

\multicolumn{2}{l}{\textit{Policy Architecture}} \\
Image resolution & $128\times128$ \\
Input per view & RGB + 2D coordinates \\
CNN channels & [32, 64, 64, 64] \\
Kernel sizes & [5, 3, 3, 3] \\
Convolution stride & 2 \\
Feature dimension per view & 256 \\
Action MLP hidden dimensions & [512, 512, 512] \\
Auxiliary MLP hidden dimensions & [512, 512] \\

\midrule
\multicolumn{2}{l}{\textit{On-Policy Distillation}} \\
Episodes per round & 64 \\
FIFO capacity (transitions) & 400,000 \\
Maximum rounds after initialization & 40 \\
Updates in round 0 / per later round & 4,000 / 2,000 \\
Teacher mixing coefficient $\beta_j$ & $1.0 \rightarrow 0.1$ \\
Linear decay rounds & 10 \\
Auxiliary loss weight $\lambda$ & 0.5 \\
Huber threshold & 1.0 \\

\midrule
\multicolumn{2}{l}{\textit{Optimization}} \\
Optimizer & Adam \\
Batch size & 512 \\
Learning rate & $5\times10^{-4}$ to $5\times10^{-5}$ \\
Learning rate schedule & Cosine decay \\
Gradient norm clipping & 1.0 \\
\bottomrule
\end{tabular*}
\end{table}

\subsection{Policy Architecture and Training}
\label{app:training}

Table~\ref{tab:app_settings} summarizes the student
architecture and training hyperparameters on DexJoCo.
We use a separate CNN for each camera view and augment
each RGB image with two normalized pixel-coordinate
channels. Each encoder is followed by a linear
projection, layer normalization, and an ELU activation.
On EmbodiedSWE, episodes can span multiple data
collection rounds to accommodate longer task horizons.

\noindent\textbf{Evaluation.}
We use one training seed per configuration. Reported standard deviations reflect variation across test seeds for a single trained policy. We select checkpoints and teacher versions based on validation success, preferring earlier candidates on ties. The implementation stops refinement upon 100\% success. 

\subsection{Baseline Implementation and Evaluation}
\label{app:adc}

\noindent\textbf{ADC on DexJoCo.}
We reproduce ADC~\cite{ADC} using GPT-6.1-Sol for both program authoring and data curation. The initial student uses the same architecture as CGPL with auxiliary supervision disabled and is trained for 4,000 gradient updates on 100 generated demonstrations.

\begin{table*}[!t]
\centering
\caption{\textbf{Per-task success rates (\%) on DexJoCo
under the rand-obj setting.}
All three coding agent models use OPD with Aux. The three ablations use the same teachers as the GPT-6.1-Sol experiments. Teacher and student success rates are evaluated on the development and test sets respectively.}
\label{tab:app_tasks}

\setlength{\tabcolsep}{3pt}
\begin{tabular*}{\textwidth}
{@{\extracolsep{\fill}}lccccccccc@{}}
\toprule
& \multicolumn{3}{c}{\textbf{Distillation Ablations}}
& \multicolumn{2}{c}{\textbf{GPT-6.1-Sol}}
& \multicolumn{2}{c}{\textbf{Claude Sonnet 5.5}}
& \multicolumn{2}{c}{\textbf{Qwen4-Max}} \\
\cmidrule(lr){2-4}
\cmidrule(lr){5-6}
\cmidrule(lr){7-8}
\cmidrule(lr){9-10}
\textbf{Task}
& \textbf{BC}
& \textbf{BC + Aux}
& \textbf{OPD}
& Teacher & Student
& Teacher & Student
& Teacher & Student \\
\midrule

\multicolumn{10}{l}{\textit{Single-arm}} \\

Hammer Nail
& 48.7 & 95.3 & 100.0
& 99.3 & 100.0
& 100.0 & 98.7
& 100.0 & 92.7 \\

Click Mouse
& 70.7 & 29.3 & 100.0
& 100.0 & 100.0
& 100.0 & 100.0
& 100.0 & 100.0 \\

Pick Bucket
& 90.0 & 81.3 & 98.7
& 100.0 & 97.3
& 100.0 & 97.3
& 96.0 & 82.0 \\

Pinch Tongs
& 62.0 & 66.7 & 98.7
& 100.0 & 95.3
& 99.3 & 88.0
& 100.0 & 100.0 \\

Fold Glasses
& 0.0 & 0.0 & 98.7
& 95.3 & 98.0
& 0.7 & 2.0
& 3.3 & 12.0 \\

Water Plant
& 84.0 & 88.0 & 90.7
& 100.0 & 99.3
& 100.0 & 99.3
& 100.0 & 98.0 \\

\midrule
\multicolumn{10}{l}{\textit{Bimanual}} \\

Unlock iPad
& 98.0 & 0.0 & 100.0
& 100.0 & 100.0
& 98.0 & 97.3
& 100.0 & 98.7 \\

Hanoi
& 0.0 & 22.0 & 100.0
& 100.0 & 98.0
& 94.0 & 86.7
& 3.3 & 0.0 \\

Assembly
& 2.7 & 0.0 & 85.3
& 99.3 & 94.0
& 97.3 & 96.7
& 0.7 & 0.7 \\

Microwave
& 78.0 & 81.3 & 98.7
& 100.0 & 100.0
& 98.7 & 97.3
& 98.0 & 89.3 \\

Photograph
& 100.0 & 0.0 & 100.0
& 100.0 & 100.0
& 100.0 & 100.0
& 100.0 & 100.0 \\

\midrule
\textbf{Average}
& 57.6 & 42.2 & 97.3
& 99.5 & 98.4
& 89.8 & 87.6
& 72.8 & 70.3 \\
\bottomrule
\end{tabular*}
\end{table*}

\noindent\textbf{EmbodiedSWE.}
\label{app:embodiedswe}
To match the evaluation criteria of EmbodiedSWE-Gen~\cite{EmbodiedSWE}, we adopt relaxed success criteria for three tasks and retain the native criteria for the remaining five. Clear Organic Objects requires at least one object to settle in the bin. Pen Holder requires at least one pen to satisfy the insertion, orientation, and settling criteria. Slice requires at least three pieces.

\section{Supplementary Experiments}
\label{app:additional}

\subsection{Per-Task Results on DexJoCo}
\label{app:agent_models}
\label{app:distillation}

\noindent\textbf{Comparison across coding agents.}
Table~\ref{tab:app_tasks} reports the success rates of both programmatic teachers and their corresponding students. Performance differences across coding agent models are already apparent in teacher construction. On Fold Glasses, the teacher generated by Claude Sonnet 5.5 achieves only 0.7\% success. Similarly, the teachers generated by Qwen4-Max achieve 3.3\% and 0.7\% success on Hanoi and Assembly, respectively. These results suggest that the capabilities of coding agents can directly constrain the quality of supervision available for policy learning.
\begin{figure}[!t]
\centering
\begin{minipage}{0.80\columnwidth}
\centering\footnotesize\ttfamily
\includegraphics[width=\linewidth]{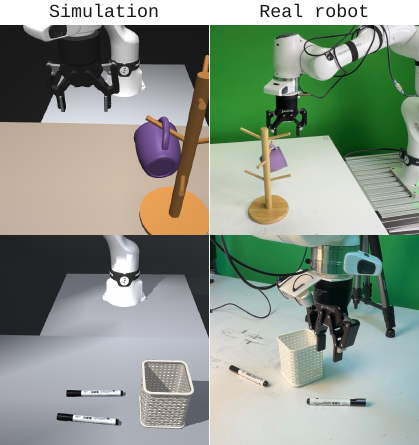}
\end{minipage}
\caption{\textbf{Simulation and real-world counterparts
for Hang Mug (top) and Collect Pens (bottom).}}
\label{fig:app_scenes}
\end{figure}

\noindent\textbf{Distillation ablations.}
For each task, we retain the teacher selected in
the main GPT-6.1-Sol experiment and train three
additional students. BC fixes $\beta_j=1$, and
variants without auxiliary supervision set
$\lambda=0$. All four variants share the same
training budget. Excluding Photograph and Unlock
iPad, adding Aux to BC increases the average
success rate across the remaining nine tasks
by 3.1 percentage points.

\subsection{Example of Teacher Refinement}
\label{app:refinement}

On Microwave (Fig.~\ref{fig:refinement_cases}(a)), the initial teacher detects a missed grasp only when the fingers curl and the arm nearly stops. Consequently, if the arm continues moving after a missed grasp, the teacher may fail to initiate recovery. The coding agent revises the detection logic as follows.

\begin{quote}
\footnotesize\ttfamily
\noindent\# Initial teacher\\
miss = flex > 1.15 and speed < 0.015\\[4pt]
\# Refined teacher\\
stalled = flex > 1.15 and speed < 0.015\\
far = norm(palm - grip) > 0.060\\
miss = stalled or (flex > 0.65 and far)
\end{quote}

Here, \texttt{flex} denotes mean finger joint flexion, \texttt{speed} denotes arm speed, and \texttt{palm} and \texttt{grip} denote the current palm position and target grasp position, respectively. The refined teacher additionally detects a missed grasp when the fingers curl while the palm is more than 6\,cm from the target, allowing it to reopen the hand and retry even while the arm is still moving.

\begin{table}[!t]
\centering
\caption{\textbf{Selected domain randomization
parameters for sim-to-real transfer.}}
\label{tab:app_dr}

\begin{tabular*}{\columnwidth}
{@{\extracolsep{\fill}}llr@{}}
\toprule
Task & Parameter & Range \\
\midrule

Hang Mug
& Mug position offset & $\pm4$\,cm \\
& Rack position offset & $\pm2$\,cm \\
& Rack yaw offset & $\pm0.15$\,rad \\

\midrule
Collect Pens
& Pen mass & 14--17.5\,g \\
& Holder mass & 100--130\,g \\
& Pen friction coefficient & 0.30--0.60 \\
& Holder friction coefficient & 0.25--0.55 \\

\midrule
Sort Cubes
& Lighting scale & 0.70--1.35 \\
& Albedo scale & 0.75--1.30 \\

\bottomrule
\end{tabular*}
\end{table}

\section{Sim-to-Real Transfer}
\label{app:real_world}

\noindent\textbf{Visual observations.}
Fig.~\ref{fig:app_scenes} shows the simulated and real-world environments for two manipulation tasks. We use the same observation processing pipeline in simulation and on the real robot. While the fixed camera provides a global view of the workspace, fine-grained interactions between the gripper and objects may occupy only a small portion of the image. To preserve local visual details, we project a point 5\,cm below the tool center point into the fixed camera image and extract a $384\times384$ crop centered on the projection. This allows the local view to follow the gripper without requiring explicit object detection or tracking.

\noindent\textbf{Domain randomization.}
To mitigate discrepancies between simulation and the real world, we randomize visual appearance, object configurations, and physical properties during policy training. We vary lighting and surface albedo to account for differences in rendering and illumination, and randomize object masses and friction coefficients to accommodate uncertainties in contact dynamics. We also vary initial object placements to expose the policy to diverse spatial configurations. Table~\ref{tab:app_dr} summarizes selected randomization ranges for each task.

\end{document}